\documentclass[letterpaper,journal]{IEEEtran}
\usepackage[T1]{fontenc}
\usepackage[utf8]{inputenc}
\usepackage{amsmath,amssymb,graphicx,booktabs,tabularx,array,microtype,cite,url,placeins}
\newcolumntype{Y}{>{\centering\arraybackslash}X}
\title{SSP-DINO-Net: Spatial--Spectral and Polar-Frequency Enhanced DINOv3 Network for UAV-to-Satellite Cross-View Geo-Localization}
\author{Weidong Huang, Zhou Yang, Pu Wang, Sheng Nie, Xiaohuan Xi, Zijia Wang, Cheng Wang%
\thanks{This work was supported by the National Key Research and Development Program of China under Grant 2023YFB3907401.}%
\thanks{W. Huang is with the School of Geomatics and Aerospace Information, Henan Polytechnic University, Jiaozuo, China, and the International Research Center of Big Data for Sustainable Development Goals (CBAS) and the Aerospace Information Research Institute, Chinese Academy of Sciences, Beijing, China.}%
\thanks{Z. Yang, S. Nie, and X. Xi are with the International Research Center of Big Data for Sustainable Development Goals (CBAS) and the Aerospace Information Research Institute, Chinese Academy of Sciences, Beijing, China.}%
\thanks{P. Wang is with the School of Land Science and Technology, China University of Geosciences (Beijing), Beijing 100083, China, and the Hebei Key Laboratory of Aerospace Information and Intelligentized Surveying and Mapping, China University of Geosciences (Beijing), Beijing 100083, China.}%
\thanks{Z. Wang is with the School of Land Science and Technology, China University of Geosciences (Beijing), Beijing 100083, China, and the Hebei Key Laboratory of Aerospace Information and Intelligentized Surveying and Mapping, China University of Geosciences (Beijing), Beijing 100083, China.}%
\thanks{C. Wang is with the School of Land Science and Technology, China University of Geosciences (Beijing), Beijing 100083, China, and the School of Geomatics and Aerospace Information, Henan Polytechnic University, Jiaozuo, China.}%
\thanks{Corresponding author: Zhou Yang (e-mail: yangzhou@aircas.ac.cn).}}
\usepackage{placeins}
\begin{document}
\maketitle
\begin{abstract}
UAV-to-satellite cross-view geo-localization provides an effective alternative for autonomous UAV positioning in Global Navigation Satellite System (GNSS)-denied environments. However, substantial disparities in imaging scale and field of view give rise to shifts in local spatial structures and frequency statistics, while variations in UAV heading alter the spatial organization of visual features, collectively degrading cross-view matching reliability and localization accuracy. Moreover, conventional task-specific models often require extensive annotated data and prolonged training. To address these challenges, this paper proposes the Spatial--Spectral and Polar-Frequency Enhanced DINOv3 Network (SSP-DINO-Net). The network leverages a remote-sensing-pretrained DINOv3 backbone, restricting parameter updates to its final two Transformer blocks to retain pretrained representations while facilitating task-specific adaptation. To mitigate scale- and field-of-view-induced feature shifts, a Zero-Init Spatial--Spectral Adapter (ZSSA) jointly refines patch-level representations through local spatial interactions and frequency modulation, with zero-initialized residual scaling limiting perturbations to pretrained features during initial adaptation. Building upon the adapted representations, a Polar--Frequency Aggregator (PFA) organizes local features in radial--angular coordinates and extracts Fourier magnitude responses along the angular dimension, thereby improving descriptor stability under heading variations. Experiments on UAV-VisLoc and SUES-200 demonstrate that SSP-DINO-Net outperforms most representative state-of-the-art methods across diverse cross-view imaging conditions. Further evaluations with varying training-data scales and epoch budgets show that the network maintains high retrieval accuracy with limited training samples and fewer training epochs, highlighting its data efficiency and training effectiveness. The code is available at \url{https://github.com/getmonsky/SP-DINO-Net}.
\end{abstract}

\section{Introduction}

Reliable position estimation is essential for unmanned aerial vehicles (UAVs) engaged in remote sensing and mapping, disaster monitoring, and exploration of unfamiliar environments \cite{ref1}. However, signal obstruction and interference can compromise the availability and reliability of Global Navigation Satellite System (GNSS) measurements, making continuous positioning difficult in GNSS-denied environments \cite{ref2}. UAV-to-satellite cross-view geo-localization provides an alternative by matching onboard UAV images with georeferenced satellite imagery, enabling absolute geographic position estimation without continuous reliance on GNSS signals \cite{ref2}.

Early UAV-to-satellite geo-localization methods primarily relied on local keypoints, handcrafted or learned descriptors, and geometric verification to establish cross-view correspondences \cite{ref18}. Although these methods provide interpretable geometric relationships, their performance often deteriorates in low-texture regions, repetitive environments, and scenes with substantial viewpoint or scale differences, particularly when searching large satellite image databases \cite{ref5}. Subsequent approaches based on convolutional neural networks (CNNs) and Transformers have introduced learned cross-view representations, incorporating local structural modeling, feature aggregation, hard-sample mining, and metric learning to improve retrieval accuracy \cite{ref4,ref67,ref25}. However, many task-specific approaches require substantial annotated data and extensive training to learn discriminative representations for cross-view matching \cite{ref14}.

Large-scale self-supervised pretraining offers a means of reducing dependence on task-specific supervision \cite{ref8}. Models pretrained on extensive image collections provide transferable semantic and structural features for downstream recognition and retrieval tasks \cite{ref9}. Recent studies have demonstrated the utility of DINO-based representations for visual place recognition. AnyLoc employs DINOv2 features for place recognition across diverse environments \cite{ref10}. Revisit Anything combines DINOv2 with the Segment Anything Model (SAM) to construct semantic region-based representations \cite{ref11}. CricaVPR exploits DINOv2 features to learn discriminative descriptors for visual place recognition \cite{ref12}. While these studies demonstrate the value of pretrained visual representations, their application to UAV-to-satellite matching requires further consideration of cross-view appearance and geometric differences.

Adapting pretrained representations to UAV-to-satellite geo-localization requires balancing the preservation of transferable features with the learning of task-specific information \cite{ref13}. A frozen backbone retains pretrained representations but may not adequately accommodate the appearance and structural differences between UAV and satellite imagery. Full fine-tuning offers greater flexibility but involves updating substantially more parameters and may increase the risk of overfitting when task-specific training data are limited \cite{ref14}. Selective fine-tuning, together with targeted feature adaptation, offers a way to balance these requirements. The remaining challenge is to adapt the features most affected by cross-view imaging differences without unnecessarily altering the pretrained representation.

UAV and satellite images of the same geographic region can differ substantially in acquisition altitude, field of view, ground sampling distance, and viewing geometry \cite{ref57,ref15}. Consequently, the same geographic structures may exhibit different apparent scales, projected layouts, and local spatial-frequency responses. Variations in UAV heading further change the angular arrangement of visual features \cite{ref16,ref68}, reducing descriptor consistency between images of the same location. Existing methods have explored semantic adaptation and multi-scale feature learning, but jointly modeling local spatial-frequency discrepancies and heading-related feature changes within pretrained representations remains challenging. These two factors motivate a feature adaptation mechanism that accounts for local spatial and frequency characteristics, together with an aggregation strategy that reduces sensitivity to angular rearrangements.

This paper proposes the Spatial--Spectral and Polar-Frequency Enhanced DINOv3 Network (SSP-DINO-Net) for UAV-to-satellite cross-view geo-localization with limited training data and training budgets. The network employs a DINOv3 backbone pretrained on remote-sensing imagery. Within the backbone, only the final two Transformer blocks are fine-tuned, while the preceding blocks remain frozen. A Zero-Init Spatial--Spectral Adapter (ZSSA) combines local spatial interactions with frequency modulation to refine patch-level representations affected by scale and field-of-view differences. Zero-initialized residual scaling limits the influence of the adaptation branch at the beginning of training, helping preserve pretrained features during initial adaptation. The refined features are then processed by a Polar--Frequency Aggregator (PFA), which organizes them in radial--angular coordinates and extracts Fourier magnitude responses along the angular dimension. Fourier magnitudes are invariant to ideal circular shifts along this dimension, providing a basis for reducing descriptor sensitivity to heading changes. The resulting structural features are fused with the global CLS token to construct a unified descriptor for cross-view retrieval.

\emph{The main contributions of this paper are summarized as follows:}
\begin{enumerate}
\item To reduce the dependence of UAV-to-satellite geo-localization on extensive task-specific training, we propose SSP-DINO-Net, a framework that adapts a remote-sensing-pretrained DINOv3 backbone through selective fine-tuning and targeted feature adaptation. By retaining most pretrained backbone parameters, the framework limits the extent of backbone adaptation while learning discriminative features for cross-view retrieval. Experiments with varying training-data scales and epoch budgets show that SSP-DINO-Net maintains competitive retrieval accuracy with fewer training samples and training epochs.
\item To address spatial-frequency discrepancies between UAV and satellite imagery and the sensitivity of visual descriptors to heading variations, we develop two complementary modules: the Zero-Init Spatial--Spectral Adapter (ZSSA) and the Polar--Frequency Aggregator (PFA). ZSSA combines local spatial interactions with frequency modulation to refine patch-level representations while limiting initial perturbations to pretrained features. PFA organizes the adapted features in radial--angular coordinates and aggregates angular Fourier magnitude responses to reduce descriptor sensitivity to heading changes, improving their stability for cross-view matching.
\end{enumerate}

\section{Related Work}

\subsection{Local Feature Matching and Geometric Constraints for Cross-View Geo-Localization}

Early cross-view geo-localization methods relied on local feature matching and geometric constraints to establish correspondences between images acquired from different viewpoints \cite{ref17,ref18}. These methods typically extract keypoints from query and reference images, identify candidate matches using local descriptors, and reject inconsistent matches through geometric verification. By enforcing spatial consistency among matched features, geometric constraints provide information beyond appearance similarity \cite{ref18}. Such approaches have been applied to aerial image retrieval and cross-view localization, but their reliability depends on the repeatability of local features across imaging conditions. Substantial differences in viewing direction and image scale can alter the projected appearance of geographic structures, reducing the number of reliable correspondences \cite{ref19}.

Learned local descriptors have been introduced to improve matching under viewpoint changes, scale variations, and low-texture conditions. By learning features associated with relatively stable structures, such as road boundaries and building contours, these methods can improve correspondence estimation compared with handcrafted descriptors. Geometric constraints and terrain information have also been incorporated to verify candidate matches \cite{ref43}. Nevertheless, local matching requires sufficient image overlap and distinguishable structures in both views. When these conditions are not satisfied, descriptor learning and geometric verification alone may be insufficient to establish reliable correspondences.

Large satellite reference databases introduce additional difficulties. Repetitive building layouts, similar road networks, and visually homogeneous regions can produce multiple plausible matching candidates \cite{ref21}. Although geometric verification helps reject incorrect matches, reliable geometric estimation becomes difficult when too few valid correspondences are available \cite{ref22}. These limitations are particularly relevant to UAV-to-satellite geo-localization, where query and reference images may differ substantially in spatial coverage and viewing geometry.

\subsection{Deep Cross-View Representations and Global Descriptor Learning}

Deep learning has enabled cross-view geo-localization methods to learn discriminative image representations rather than relying exclusively on explicit local correspondences. Convolutional neural network (CNN)-based methods map UAV and satellite images into a shared feature space, encouraging similar representations for images of the same location \cite{ref4,ref67,ref30}. Global descriptors derived from these features capture scene-level information and reduce dependence on individual keypoint matches \cite{ref39,ref30}. Transformer-based architectures further model spatial relationships between distant image regions \cite{ref25}, while region alignment and cross-view relational learning exploit structural correspondences to improve representation consistency across viewpoints \cite{ref26}.

Cross-view representation learning must also account for differences in imaging geometry. Changes in flight altitude and field of view affect the apparent scale and spatial coverage of geographic structures \cite{ref57,ref27}. Multi-scale feature extraction and regional relationship modeling have therefore been employed to capture structures appearing at different resolutions or within partially overlapping regions \cite{ref27,ref61}. Other approaches incorporate orientation-aware representations, local relationship modeling, or candidate refinement to distinguish visually similar locations \cite{ref29}. These methods extend cross-view representation learning beyond global semantic similarity by incorporating spatial structure and geometric variation.

Many cross-view models employ specialized network components and supervision strategies to learn discriminative relationships between UAV and satellite imagery \cite{ref30}. When training data provide insufficient coverage of geographic environments, image scales, fields of view, or UAV headings, the learned relationships may not transfer reliably to unseen conditions \cite{ref31}. The ability of these models to handle unfamiliar imaging conditions therefore depends partly on whether the training data adequately represent the relevant geographic and geometric variations.

\subsection{Vision Foundation Models and Feature Adaptation for Cross-View Geo-Localization}

Large-scale visual pretraining provides transferable representations that reduce the need to learn visual features entirely from task-specific data \cite{ref8,ref9}. Pretrained models capture semantic information and local structural patterns useful for recognition and retrieval \cite{ref9}. Pretraining on remote-sensing imagery further exposes models to geographic structures and imaging characteristics relevant to aerial observations \cite{ref32,ref33,ref34}. However, general-purpose and remote-sensing pretraining objectives do not necessarily establish correspondences between UAV and satellite views of the same location \cite{ref32,ref34}. Task-specific adaptation is therefore needed to improve the geographic discriminability of pretrained features for cross-view retrieval \cite{ref14,ref43}.

The choice of feature representation is important for this adaptation. Conventional visual place recognition methods often construct a single global descriptor to summarize image content \cite{ref37}. Although global descriptors provide compact representations for efficient retrieval, the aggregation process may obscure spatial relationships among local structures that are useful for distinguishing visually similar locations. In contrast, patch tokens from self-supervised Vision Transformers retain spatially distributed information that can represent roads, building boundaries, and other geographic patterns \cite{ref8,ref9}. DINO-based representations have demonstrated strong transferability in visual recognition and place recognition tasks \cite{ref10,ref12}. DINOv2 and DINOv3 provide spatially distributed patch-level features that can support downstream visual representation learning \cite{ref9,ref41}. Nevertheless, effective UAV-to-satellite matching still requires these representations to accommodate variations in image scale, field of view, and viewing geometry.

Recent studies have investigated different strategies for adapting pretrained representations and constructing retrieval descriptors. Parameter-efficient adaptation updates selected model parameters or introduces lightweight trainable components, reducing the need to fine-tune the entire backbone \cite{ref14,ref63}. Descriptor aggregation methods combine dense local features into discriminative image-level representations \cite{ref42,ref51}. Depth estimates and structural priors have also been incorporated to model geometric relationships between views \cite{ref43}. Multi-scale spatial modeling addresses differences in the apparent size and distribution of geographic structures \cite{ref44}, while frequency-aware processing provides an additional means of representing variations in visual feature responses \cite{ref45}.

These studies address different aspects of cross-view representation learning. Variations in image scale and field of view affect the spatial organization and frequency characteristics of local features, whereas heading changes alter the angular arrangement of visual structures used for descriptor construction. Global aggregation alone may not compensate for discrepancies already present in local representations, while adapting local features does not necessarily produce descriptors that remain stable under heading variations. Local feature adaptation and descriptor aggregation therefore address complementary aspects of cross-view variation. For pretrained vision models, an important question is how to accommodate spatial--frequency changes at the patch level while reducing heading sensitivity during descriptor construction, without relying on extensive task-specific training.

\section{Proposed Method}

\subsection{Problem Formulation}

Cross-view geo-localization is formulated as an image-retrieval problem. Given a UAV query image $I_q$ and a georeferenced satellite gallery $\mathcal{G}=\{I_s^j\}_{j=1}^{M}$, the objective is to retrieve the most similar geographical candidate in a shared descriptor space \cite{ref46}. With a feature encoder $f(\cdot;\Theta)$ and similarity function $S(\cdot,\cdot)$, the selected gallery index is

\begin{equation}\tag{1}\label{eq:1}j^{*}=\arg\max_{j\in\{1,\ldots,M\}}S\!\left(f(I_q;\Theta),f(I_s^j;\Theta)\right).\end{equation}

The resulting descriptors are $\ell_2$-normalized, and cosine similarity is used for both UAV-to-satellite and satellite-to-UAV retrieval.

\subsection{Overall SSP-DINO-Net Architecture}

As illustrated in Fig. 1, the UAV query and satellite reference images are processed by a shared remote-sensing-pretrained DINOv3 encoder. The global CLS token and local patch tokens are retained. Most backbone parameters are frozen, whereas the last two Transformer blocks are trainable. The local patch representation is subsequently adjusted by ZSSA, transformed into a radial--angular representation by PFA, and aggregated through angular Fourier magnitudes. The resulting structural descriptor is fused with the CLS token and projected into a common retrieval space.

\begin{figure*}[!t]\centering\includegraphics[width=0.94\textwidth]{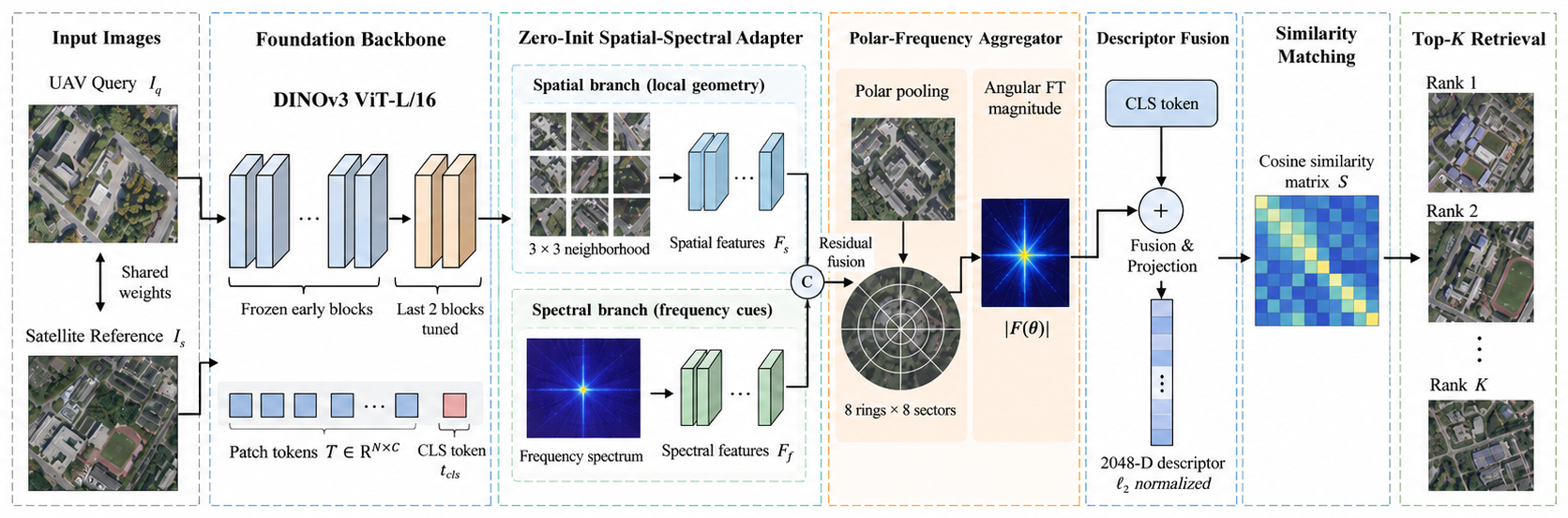}\caption{Overview of the proposed SSP-DINO-Net framework.}\label{fig:1}\end{figure*}

\subsection{DINOv3 Backbone and Zero-Init Spatial--Spectral Adapter}

A remote-sensing-pretrained DINOv3 ViT-L/16 is employed as the shared encoder, following the DINOv3 visual pretraining framework \cite{ref41}. In the proposed configuration, full-backbone fine-tuning is avoided: only the final two Transformer blocks are updated, while the remaining pretrained blocks are frozen. This is an implementation choice of SSP-DINO-Net; the original Vision Transformer formulation provides the patch-token architecture, not evidence for the present fine-tuning schedule \cite{ref47}. For an input image $I\in\mathbb{R}^{H\times W\times 3}$, nonoverlapping $16\times16$ patches are embedded as $N$ tokens:

\begin{equation}\tag{2}\label{eq:2}T_0=[t_1,t_2,\ldots,t_N],\quad T_0\in\mathbb{R}^{N\times C},\quad N=\frac{HW}{16^2}.\end{equation}

Here, $C$ denotes the token dimension. The CLS token and patch tokens are combined with positional embeddings before entering the Transformer:

\begin{equation}\tag{3}\label{eq:3}Z_0=[t_{\mathrm{cls}};T_0]+E_{\mathrm{pos}}.\end{equation}

After $L$ Transformer blocks, the representation is

\begin{equation}\tag{4}\label{eq:4}Z_L=[t_{\mathrm{cls}}^{L};T^{L}].\end{equation}

The CLS token provides global semantic context, whereas $T^{L}\in\mathbb{R}^{N\times C}$ retains dense local information. The patch tokens are reshaped into a spatial feature map:

\begin{equation}\tag{5}\label{eq:5}X\in\mathbb{R}^{H_f\times W_f\times C}.\end{equation}

Although pretrained representations encode semantic and structural cues, their objectives do not explicitly enforce cross-view consistency. A Zero-Init Spatial--Spectral Adapter is therefore introduced after the patch-token representation. The proposed ZSSA uses parallel spatial and spectral branches to produce residual corrections to the pretrained feature map:

\begin{equation}\tag{6}\label{eq:6}X_a=X+\alpha_sF_s+\alpha_fF_f.\end{equation}

Here, $F_s$ and $F_f$ are spatial and spectral features, and $\alpha_s$ and $\alpha_f$ are trainable residual scales. For a patch position $p$ with neighborhood $\mathcal{N}(p)$, local spatial interactions are modeled by

\begin{equation}\tag{7}\label{eq:7}F_s(p)=\mathcal{S}\!\left(\{X(q)\mid q\in\mathcal{N}(p)\}\right).\end{equation}

A $3\times3$ neighborhood is used to aggregate local patch responses; its suitability for cross-view retrieval is assessed through the present ablation experiments. In parallel, a two-dimensional discrete Fourier transform is applied along the spatial axes:

\begin{equation}\tag{8}\label{eq:8}\begin{aligned}\widehat{X}(u,v)=\sum_{x=0}^{H_f-1}\sum_{y=0}^{W_f-1}X(x,y)\\[-2pt]\cdot\exp\!\left[-\mathrm{i}2\pi\left(\frac{ux}{H_f}+\frac{vy}{W_f}\right)\right].\end{aligned}\end{equation}

The Fourier response can be decomposed into magnitude and phase:

\begin{equation}\tag{9}\label{eq:9}A(u,v)=|\widehat X(u,v)|,\quad\Phi(u,v)=\arg\widehat X(u,v).\end{equation}

Fourier-domain adaptation has been investigated for mitigating visual domain shifts through manipulation of frequency-domain information \cite{ref64}. The distinction between Fourier magnitude and phase has been examined in classical signal-reconstruction analysis \cite{ref65}. Here, the Fourier representation is used as an input to a learned modulation branch rather than as a direct domain-transfer operation; the proposed modulation is not the FDA procedure. In the proposed adapter, a learnable modulation function is used to adjust the spectral response:

\begin{equation}\tag{10}\label{eq:10}\widehat X_m(u,v)=M(u,v)\odot\widehat X(u,v).\end{equation}

The modulated spectrum is returned to the spatial domain by the inverse Fourier transform:

\begin{equation}\tag{11}\label{eq:11}F_f=\mathcal{F}^{-1}(\widehat X_m).\end{equation}

To avoid an abrupt perturbation of the pretrained representation, both residual scaling parameters are initialized to zero:

\begin{equation}\tag{12}\label{eq:12}\alpha_s=0,\qquad\alpha_f=0.\end{equation}

Consequently, the initial adapter is an identity mapping:

\begin{equation}\tag{13}\label{eq:13}X_a=X.\end{equation}

As task-specific optimization proceeds, spatial and spectral corrections are gradually introduced through the residual branches.

\begin{figure}[!tbp]\centering\includegraphics[width=\columnwidth]{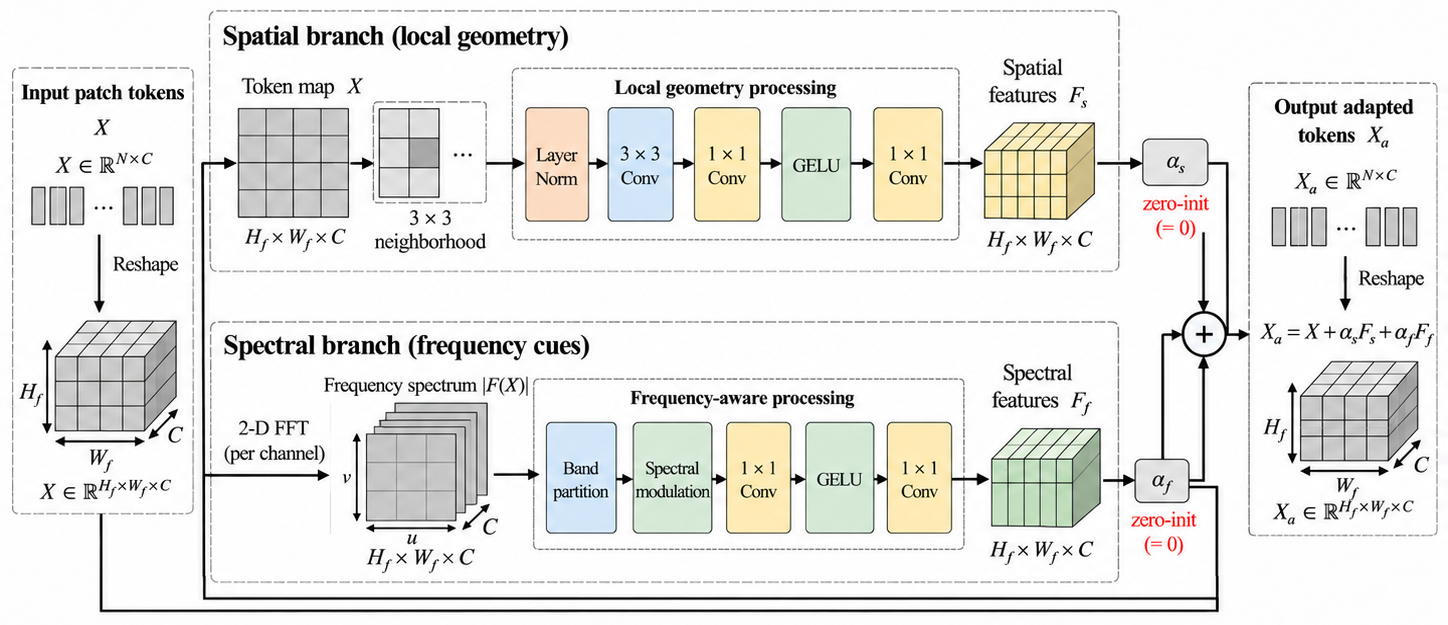}\caption{Architecture of the Zero-Init Spatial--Spectral Adapter (ZSSA).}\label{fig:2}\end{figure}

\subsection{Polar--Frequency Aggregator}

The adapted patch map remains a dense spatial representation and must be compressed into a fixed-dimensional descriptor for large-gallery retrieval. Standard pooling and token aggregation generally operate in Cartesian coordinates, where image rotation can alter the arrangement of local structures. To reduce orientation sensitivity, PFA reorganizes adapted features into radial--angular bins before angular frequency analysis. Classical Fourier-based image registration exploits the relationship between geometric transformations and Fourier-domain representations \cite{ref66}. Unlike image registration, the proposed descriptor applies angular Fourier analysis to learned, ring-pooled feature sequences. The circular-shift relation used below follows directly from the discrete Fourier transform definition and does not require an external empirical citation. For feature-map center $c=(c_x,c_y)$ and patch position $p_i=(x_i,y_i)$, the polar coordinates are defined as

\begin{equation}\tag{14}\label{eq:14}r_i=\sqrt{(x_i-c_x)^2+(y_i-c_y)^2},\end{equation}

\begin{equation}\tag{15}\label{eq:15}\theta_i=\operatorname{atan2}(y_i-c_y,x_i-c_x).\end{equation}

The map is partitioned into $R$ radial rings and $S$ angular sectors, with $R=S=8$ in the reported configuration. Let $\Omega_{r,s}$ be the patch set belonging to bin $(r,s)$. Its pooled descriptor is

\begin{equation}\tag{16}\label{eq:16}P_{r,s}=\frac{1}{|\Omega_{r,s}|}\sum_{i\in\Omega_{r,s}}X_a(i).\end{equation}

This pooling preserves the radial distribution of local structures while organizing their angular arrangement. For a fixed ring $r$, the angular sequence is

\begin{equation}\tag{17}\label{eq:17}P_r=[P_{r,0},P_{r,1},\ldots,P_{r,S-1}].\end{equation}

A one-dimensional discrete Fourier transform is applied along the angular axis:

\begin{equation}\tag{18}\label{eq:18}\widehat P_r(k)=\sum_{s=0}^{S-1}P_{r,s}\exp\!\left(-\mathrm{i}\frac{2\pi ks}{S}\right).\end{equation}

The angular Fourier magnitude is then retained:

\begin{equation}\tag{19}\label{eq:19}A_r(k)=|\widehat P_r(k)|.\end{equation}

For an ideal circular shift of $\Delta s$ sectors, the discrete Fourier shift property gives

\begin{equation}\tag{20}\label{eq:20}\widehat P_r^{\prime}(k)=\widehat P_r(k)\exp\!\left(-\mathrm{i}\frac{2\pi k\Delta s}{S}\right),\end{equation}

\begin{equation}\tag{21}\label{eq:21}|\widehat P_r^{\prime}(k)|=|\widehat P_r(k)|.\end{equation}

Therefore, the magnitude is unchanged under an exact circular shift of the discretized angular sequence. For image rotations, this relation is only approximate because of feature extraction, spatial resampling, finite angular bins, and incomplete overlap; the practical robustness of PFA is consequently assessed through the rotation experiments rather than inferred from the shift theorem alone. Magnitudes from all radial rings are concatenated:

\begin{equation}\tag{22}\label{eq:22}F_{\mathrm{pf}}=\operatorname{Concat}(A_1,A_2,\ldots,A_R).\end{equation}

\begin{figure}[!tbp]\centering\includegraphics[width=\columnwidth]{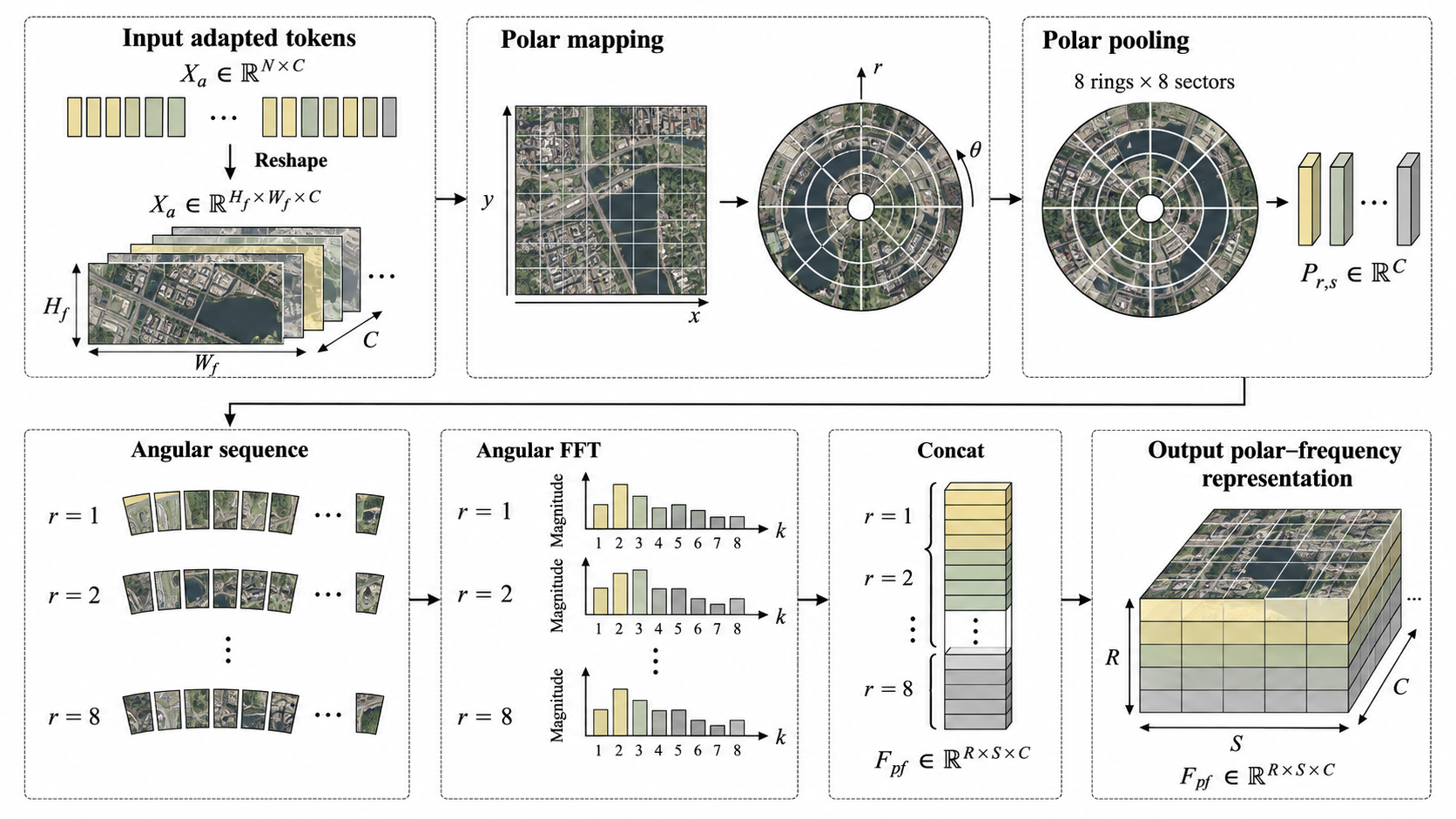}\caption{Architecture of the Polar--Frequency Aggregator (PFA).}\label{fig:3}\end{figure}

\subsection{Descriptor Construction and Bidirectional Metric Optimization}

The PFA output captures local radial--angular structure, whereas the DINOv3 CLS token provides global semantic context. The two representations are concatenated:

\begin{equation}\tag{23}\label{eq:23}z=[t_{\mathrm{cls}}^{L};F_{\mathrm{pf}}].\end{equation}

A linear projection maps the joint representation to a fixed-dimensional retrieval embedding:

\begin{equation}\tag{24}\label{eq:24}d=\varphi(z)=Wz+b.\end{equation}

The descriptor dimension is set to 2048 and normalized as

\begin{equation}\tag{25}\label{eq:25}\bar d=\frac{d}{\|d\|_2}.\end{equation}

For normalized UAV and satellite descriptors $q_i$ and $s_j$, respectively, cosine similarity is computed by

\begin{equation}\tag{26}\label{eq:26}S_{ij}=q_i^{\mathsf T}s_j.\end{equation}

The training objective combines a bidirectional, overlap-weighted contrastive term with a symmetric hardest-negative triplet term. The contrastive formulation is related to InfoNCE-based representation learning \cite{ref54} and normalized contrastive objectives \cite{ref52}, while the margin-based triplet term follows the general metric-learning principle used in FaceNet \cite{ref53}. The overlap-dependent weighting and bidirectional combination below are defined for the present UAV--satellite task and are not attributed to those prior works. The temperature-scaled similarity is

\begin{equation}\tag{27}\label{eq:27}\ell_{ij}=\frac{q_i^{\mathsf T}s_j}{\tau},\quad i,j=1,\ldots,B.\end{equation}

For a geometric overlap weight $w_i\geq0$, the softening coefficient is defined as

\begin{equation}\tag{28}\label{eq:28}\epsilon_i=1-\frac{1}{1+\exp(-kw_i)}.\end{equation}

For nonnegative overlap weights and positive $k$, larger overlap weights yield smaller $\epsilon_i$ and thus increase the contribution of the paired-positive term. This is a property of the proposed weighting function, not an empirical conclusion of the cited contrastive-learning papers. The UAV-to-satellite weighted contrastive loss is

\begin{equation}\tag{29}\label{eq:29}\begin{aligned}\mathcal L_{q\to s}=\frac1B\sum_i\Bigl\{&(1-\epsilon_i)\left[-\ell_{ii}+\log\sum_j e^{\ell_{ij}}\right]\\+&\epsilon_i\left[-\frac1B\sum_j\ell_{ij}+\log\sum_j e^{\ell_{ij}}\right]\Bigr\}.\end{aligned}\end{equation}

The corresponding satellite-to-UAV term is obtained by transposing the similarity matrix. The two directions are averaged:

\begin{equation}\tag{30}\label{eq:30}\mathcal L_{\mathrm{wNCE}}=\frac12(\mathcal L_{q\to s}+\mathcal L_{s\to q}).\end{equation}

For an anchor with positive similarity $S_i^+$ and hardest-negative similarity $S_i^-$, the triplet term is

\begin{equation}\tag{31}\label{eq:31}\mathcal L_{\mathrm{tri}}^{q\to s}=\frac1{|V|}\sum_{i\in V}[m+S_i^--S_i^+]_+.\end{equation}

Here, $m$ denotes the margin and $V$ is the set of anchors with valid negatives. A symmetric objective is obtained by averaging the two directions:

\begin{equation}\tag{32}\label{eq:32}\mathcal L_{\mathrm{tri}}=\frac12(\mathcal L_{\mathrm{tri}}^{q\to s}+\mathcal L_{\mathrm{tri}}^{s\to q}).\end{equation}

The overall UAV-VisLoc training objective is

\begin{equation}\tag{33}\label{eq:33}\mathcal L_{\mathrm{UAV}}=\mathcal L_{\mathrm{wNCE}}+\lambda_{\mathrm{tri}}\mathcal L_{\mathrm{tri}}.\end{equation}

The overlap-weighted contrastive component is designed to adjust supervision for partially overlapping pairs, while the triplet component penalizes insufficient separation between positives and hard negatives. Both terms are aligned with bidirectional retrieval.

\section{Experimental Results and Analysis}

Experiments were conducted to evaluate overall retrieval performance, component contributions, data efficiency, training-budget sensitivity, and robustness to heading variation. The datasets, evaluation protocols, implementation details, and metrics are described first; quantitative comparisons and diagnostic analyses follow.

\subsection{Experimental Setup}

\subsubsection{Datasets and Protocols}

UAV-VisLoc was used for the main comparisons, ablations, data-efficiency analysis, and rotation robustness evaluation. Its training set contains 11,685 cross-view paired edges across 1,204 training locations. The test set contains 302 UAV queries and 2,205 satellite gallery images. Three independent runs with random seeds 42, 43, and 44 were conducted, and mean values and standard deviations are reported \cite{ref56}.

SUES-200 comprises 200 geographical locations, each associated with a satellite reference image and UAV observations at 150, 200, 250, and 300 m. The official 120/80 location split was adopted. A single model was trained jointly with images from the four altitudes, and results were reported separately for each altitude \cite{ref57}.

\begin{table}[!t]\centering\caption{Datasets and evaluation protocols.}\label{tab:1}

\scriptsize\setlength{\tabcolsep}{1.8pt}\renewcommand{\arraystretch}{1.13}

\begin{tabularx}{\columnwidth}{lYYYY}\toprule

Dataset & Training places & Training pairs/samples & Test setting & Metrics \\\midrule

UAV-VisLoc & 1,204 & 11,685 pairs & 302 queries / 2,205 gallery & R@1/5/10/20, AP \\

SUES-200 & 120 & Joint training across altitudes & 80 test places; 150/200/250/300 m & R@1/5/10/20, AP \\

\bottomrule\end{tabularx}\end{table}

\subsubsection{Implementation Details}

The experiments were implemented in PyTorch and conducted on one NVIDIA RTX 3090 GPU with 24 GB of memory. Remote-sensing-pretrained DINOv3 ViT-L/16 was used as the shared backbone with 512-by-512-pixel inputs. Most backbone parameters were frozen; the final two Transformer blocks were trained at one tenth of the learning rate used for task-specific modules. ZSSA employed three frequency bands, PFA used eight rings and eight sectors, and the output descriptor had 2048 dimensions.

AdamW optimization and 16-bit mixed precision were used. UAV-VisLoc was trained for 35 epochs, with convergence monitored every five epochs on a training-only validation split. SUES-200 was trained for 40 epochs with random seed 42. For UAV-VisLoc, the temperature was set to $\tau=0.07$, the overlap mapping coefficient to $k=5$, the triplet margin to $m=0.2$, and $\lambda_{\mathrm{tri}}=0.5$. Because SUES-200 provides discrete place labels rather than continuous overlap weights, Multi-Similarity Loss, symmetric pair-triplet loss, and a lightweight place-classification loss were combined without changing the encoder, adapter, aggregator, or descriptor design \cite{ref58}.

\begin{table}[!t]\centering\caption{Main implementation parameters.}\label{tab:2}

\scriptsize\setlength{\tabcolsep}{1.8pt}\renewcommand{\arraystretch}{1.13}

\begin{tabularx}{\columnwidth}{lY}\toprule

Parameter & Value \\\midrule

Backbone & Remote-sensing-pretrained DINOv3 ViT-L/16 \\

Input resolution & 512 $\times$ 512 \\

Trainable backbone & Last 2 Transformer blocks \\

Descriptor dimension & 2048 \\

ZSSA frequency bands & 3 \\

PFA partition & 8 rings $\times$ 8 sectors \\

Optimizer & AdamW \\

Head learning rate & 5$\times$10-5 \\

Backbone learning rate & 5$\times$10-6 \\

Weight decay & 1$\times$10-4 \\

UAV pair batch / val batch & 8 / 16 \\

Precision & 16-mixed \\

UAV-VisLoc epochs & 35 \\

SUES-200 epochs & 40 \\

\bottomrule\end{tabularx}\end{table}

\subsubsection{Evaluation Metrics}

Recall at rank $K$ (R@K) and average precision (AP) were used. R@K measures whether a relevant reference image is retrieved within the first $K$ candidates; R@1 represents top-ranked retrieval success. AP evaluates the ranking of relevant images throughout the candidate list.

\subsection{Comparison With Existing Methods}

\subsubsection{UAV-VisLoc Results}

Table III compares representative methods under the UAV-VisLoc evaluation protocol \cite{ref59}. SSP-DINO-Net achieved R@1 of 98.79\% $\pm$ 0.19\%, R@5 of 100.00\%, and AP of 95.84\% $\pm$ 2.42\%. Relative to the strongest listed baseline, C$^2$FViT, the corresponding gains were 11.75, 1.05, and 4.04 percentage points. The three R@1 measurements were 99.01\%, 98.68\%, and 98.68\%; the associated AP values were 98.63\%, 94.55\%, and 94.35\%. The relatively small R@1 variation indicates stable top-ranked retrieval, whereas AP varied more across independent runs.

\begin{table}[!t]\centering\caption{Comparison with existing methods on UAV-VisLoc (\%).}\label{tab:3}

\scriptsize\setlength{\tabcolsep}{1.8pt}\renewcommand{\arraystretch}{1.13}

\begin{tabularx}{\columnwidth}{lYYYY}\toprule

Method & Backbone & R@1 (\%) & R@5 (\%) & AP (\%) \\\midrule

Game4Loc & ViT-B/16 & 80.20 & 96.53 & 87.83 \\

Global retrieval & ViT-B/16 & 80.30 & 93.94 & 86.44 \\

Token-level reranking & ViT-B/16 & 83.33 & 95.20 & 88.51 \\

ResNet-50 + Incomp-NPair & ResNet-50 & 57.24 & 78.45 & 68.82 \\

ResNet-101 + Incomp-NPair & ResNet-101 & 58.50 & 80.29 & 70.13 \\

ViT-Small & ViT-S & 63.84 & 93.94 & 76.48 \\

ViT-Base & ViT-B & 65.08 & 94.53 & 77.32 \\

LPN & ResNet-50 & 66.42 & 94.98 & 77.91 \\

FSRA & ViT & 66.92 & 95.34 & 77.50 \\

ViT-Small + Incomp-NPair & ViT-S & 84.71 & 95.28 & 89.23 \\

ViT-Base + Incomp-NPair & ViT-B & 85.80 & 97.90 & 91.05 \\

LPN + Incomp-NPair & ResNet-50 & 85.92 & 97.98 & 90.98 \\

FSRA + Incomp-NPair & ViT & 86.02 & 98.12 & 91.10 \\

C$^2$FViT & CNN--ViT & 87.04 & 98.95 & 91.80 \\

Proposed & DINOv3 ViT-L/16 & 98.79$\pm$0.19 & 100.00 & 95.84$\pm$2.42 \\

\bottomrule\end{tabularx}\end{table}

The improvement in R@1 was more pronounced than that in R@5, indicating that much of the benefit was associated with top-rank discrimination rather than merely placing a correct candidate within the top five. The concurrent AP improvement suggests that overall ranking quality was not sacrificed. Because the compared methods employ different backbone capacities, the full-model comparison should be interpreted together with the controlled ablations below.

\subsubsection{SUES-200 Results Across Flight Altitudes}

Table IV presents the UAV-to-satellite retrieval results on SUES-200 at four flight altitudes. The evaluated methods include transfer-learning baselines, established cross-view retrieval architectures, and recent adaptation-based approaches. A single SSP-DINO-Net model was evaluated across all four altitudes to examine retrieval performance under varying image scales and scene coverage.

\begin{table}[!t]\centering\caption{UAV-to-satellite retrieval comparison on SUES-200 at different flight altitudes (R@1/AP, \%).}\label{tab:4}

\scriptsize\setlength{\tabcolsep}{1.8pt}\renewcommand{\arraystretch}{1.13}

\begin{tabularx}{\columnwidth}{lYYYY}\toprule

Method / setting & 150 m R@1/AP & 200 m R@1/AP & 250 m R@1/AP & 300 m R@1/AP \\\midrule

ImageNet transfer & 8.65/12.19 & 10.13/13.95 & 13.55/17.96 & 14.27/18.84 \\

University-1652 transfer & 32.33/39.01 & 40.55/47.25 & 45.63/52.27 & 50.05/56.26 \\

SUES-200 (from scratch) & 7.40/12.44 & 8.90/14.03 & 8.05/13.94 & 7.90/14.22 \\

SUES-200 baseline & 55.65/61.92 & 66.78/71.55 & 72.00/76.43 & 74.05/78.26 \\

SUES-200 (U1652 pre-trained) & 62.30/67.45 & 69.10/73.88 & 76.50/80.69 & 80.08/83.36 \\

LCM & 43.42/49.65 & 49.42/55.91 & 54.47/60.31 & 60.43/65.78 \\

ViT-B/16 & 59.32/64.94 & 62.30/67.22 & 71.35/75.48 & 77.17/80.67 \\

LPN & 61.58/67.23 & 70.85/75.96 & 80.38/83.80 & 81.47/84.53 \\

SA\_DOM & 47.65/53.33 & 60.35/64.60 & 67.55/71.74 & 73.05/76.39 \\

PIIS-C & 65.47/69.83 & 74.20/77.88 & 81.85/84.64 & 85.90/88.12 \\

SwinV2-T & 66.40/71.64 & 77.63/81.91 & 84.62/87.73 & 90.01/92.27 \\

AdaptGeo-Small & 71.22/75.92 & 80.73/84.08 & 87.57/89.84 & 90.15/92.00 \\

Ours & 79.08/81.33 & 88.90/89.68 & 92.61/93.37 & 94.10/95.69 \\

\bottomrule\end{tabularx}\end{table}

At 150, 200, 250, and 300 m, SSP-DINO-Net obtained R@1 values of 79.08\%, 88.90\%, 92.61\%, and 94.10\%, and AP values of 81.33\%, 89.68\%, 93.37\%, and 95.69\%, respectively. Performance generally increased with flight altitude under the evaluated protocol. Relative to AdaptGeo-Small in the originally selected comparison, the R@1 differences were 7.86, 8.17, 5.04, and 3.95 percentage points. These results exceed those of most of the advanced methods included in Table IV. In particular, the improvements over AdaptGeo-Small are consistent across the four evaluated altitudes, indicating that the proposed spatial--spectral adaptation and polar--frequency aggregation are effective under the reported evaluation setting.

\subsection{Ablation Studies and Training Efficiency}

\subsubsection{Component Ablation}

Table V summarizes component ablations using the same split, training budget, and random seed 42. The complete model achieved R@1 of 99.01\%. Freezing the entire DINOv3 backbone yielded R@1 of 95.03\%, demonstrating the transferability of the remote-sensing-pretrained representation. Allowing the last two blocks to adapt improved R@1 and raised AP from 97.85\% to 98.63\%.

\begin{table}[!t]\centering\caption{Component ablation on UAV-VisLoc (seed 42, \%).}\label{tab:5}

\scriptsize\setlength{\tabcolsep}{1.8pt}\renewcommand{\arraystretch}{1.13}

\begin{tabularx}{\columnwidth}{lYYYY}\toprule

Variant & R@1 & R@5 & AP & DeltaR@1 \\\midrule

Frozen backbone & 95.03 & 96.67 & 97.85 & -3.98 \\

w/o Adapter & 76.01 & 79.08 & 86.48 & -23.00 \\

w/o Spectral branch & 76.41 & 79.89 & 81.39 & -22.60 \\

w/o Spatial branch & 88.34 & 90.41 & 94.49 & -10.67 \\

w/o Angular FFT & 92.34 & 94.34 & 91.96 & -6.67 \\

w/o Polar--FFT aggregation & 73.02 & 73.32 & 86.39 & -25.99 \\

w/o Triplet & 98.34 & 99.67 & 94.71 & -0.67 \\

Full model & 99.01 & 100.00 & 98.63 & --- \\

\bottomrule\end{tabularx}\end{table}

Removing ZSSA reduced R@1 from 99.01\% to 76.01\%. Removing the spectral branch or spatial branch caused R@1 decreases of 22.60 and 10.67 percentage points, respectively. The spatial branch supports local structural relationships, whereas the spectral branch adjusts the response to scale-dependent texture and frequency changes. Removing the complete polar--FFT aggregation reduced R@1 to 73.02\%; retaining polar organization but removing angular FFT yielded 92.34\%. These results separately support the importance of radial--angular organization and angular-frequency modeling.

When the pair-triplet term was removed, R@1 decreased by only 0.67 percentage points, whereas AP decreased from 98.63\% to 94.71\%. Thus, the triplet constraint had a smaller effect on the first retrieved candidate than on the ordering of multiple positives and difficult negatives.

\subsubsection{Training-Data and Optimization Budgets}

In the data-efficiency experiment, the number of optimization steps was fixed at 51,100 while the available training fraction was varied. In the training-budget experiment, the full dataset was retained while the number of epochs was varied. Figure 4 and Tables VI and VII report the corresponding retrieval trends.

\begin{figure}[!t]\centering\includegraphics[width=\columnwidth]{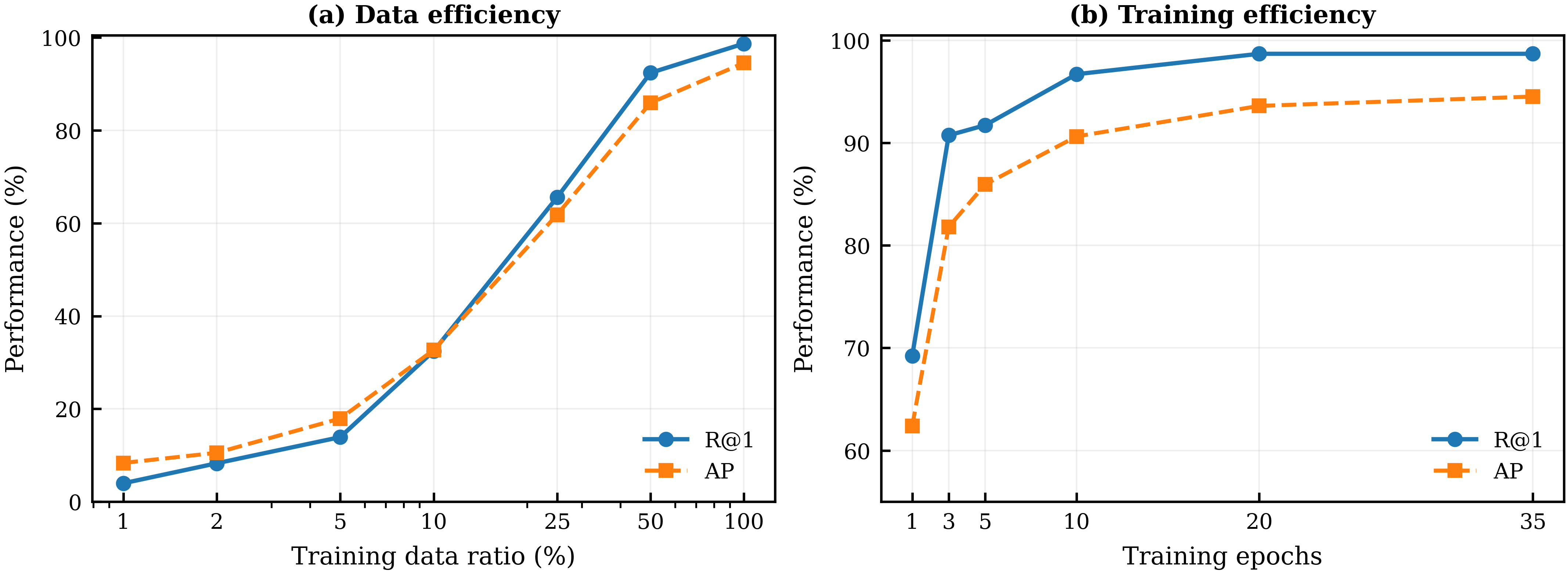}\caption{Data-efficiency and training-budget evaluation on UAV-VisLoc: (a) performance under different training-data fractions at 51,100 optimization steps; (b) performance across training epochs.}\label{fig:4}\end{figure}

\begin{figure}[!t]\centering\includegraphics[width=\columnwidth]{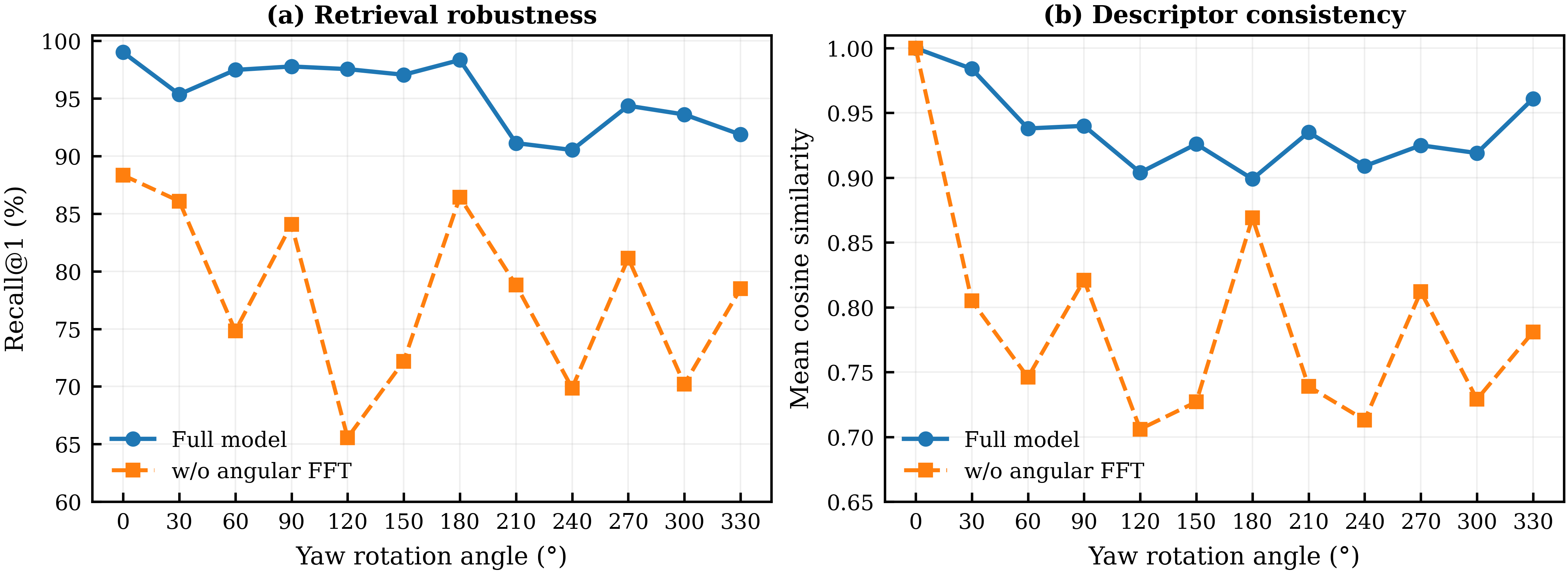}\caption{Controlled heading-rotation robustness on UAV-VisLoc: (a) R@1 as a function of rotation angle; (b) mean descriptor cosine similarity between original and rotated queries.}\label{fig:5}\end{figure}
\begin{figure}[!t]\centering\includegraphics[width=\columnwidth]{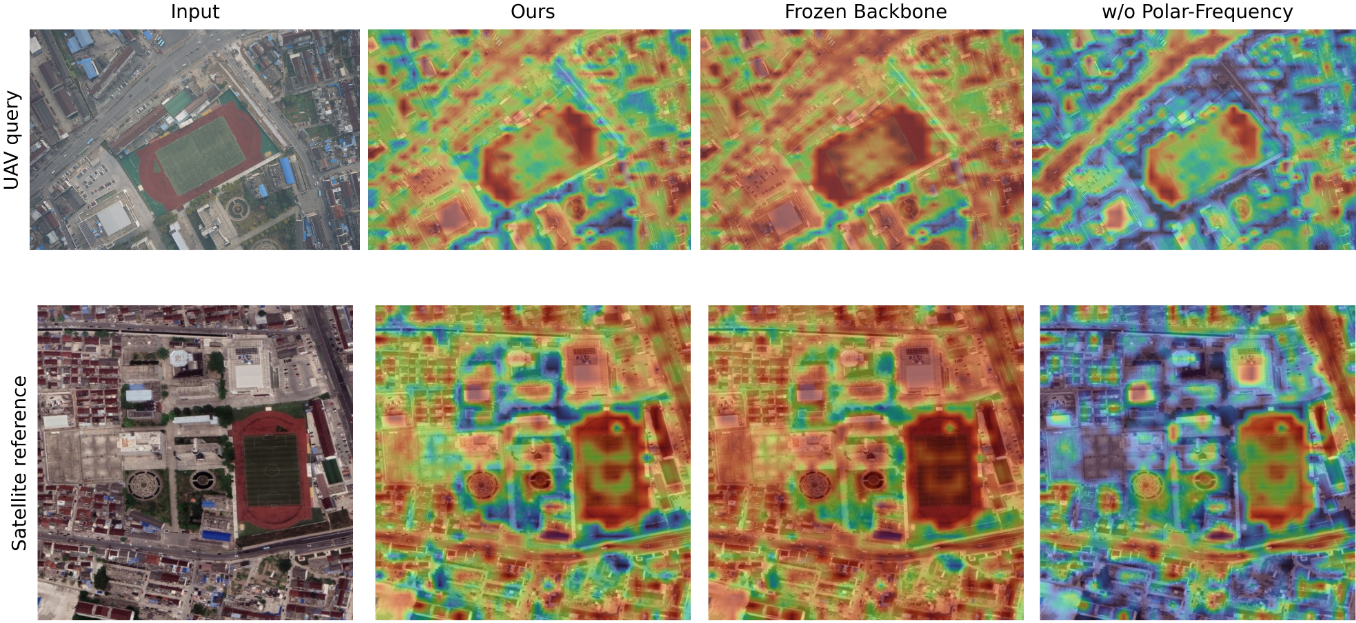}\caption{Feature-response visualization under representative ablations, including the full model, frozen backbone, and removal of polar--frequency aggregation.}\label{fig:6}\end{figure}
\begin{figure}[!t]\centering\includegraphics[width=\columnwidth]{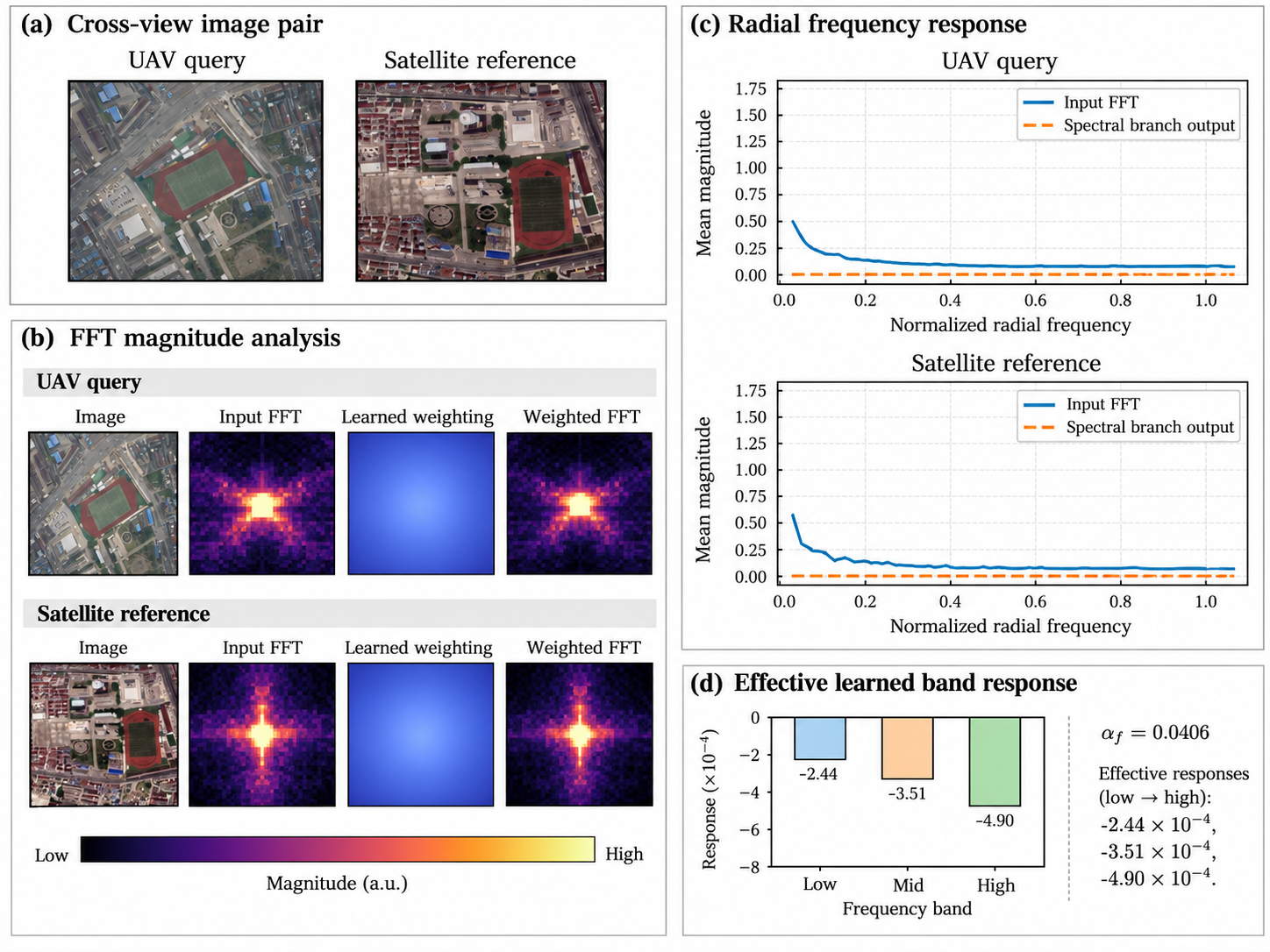}\caption{Frequency-response analysis of the ZSSA spectral branch: positive cross-view pairs, input and modulated spectra, radial responses, and effective responses in three frequency bands.}\label{fig:7}\end{figure}
\begin{figure*}[!t]
\centering
\includegraphics[width=0.82\textwidth]{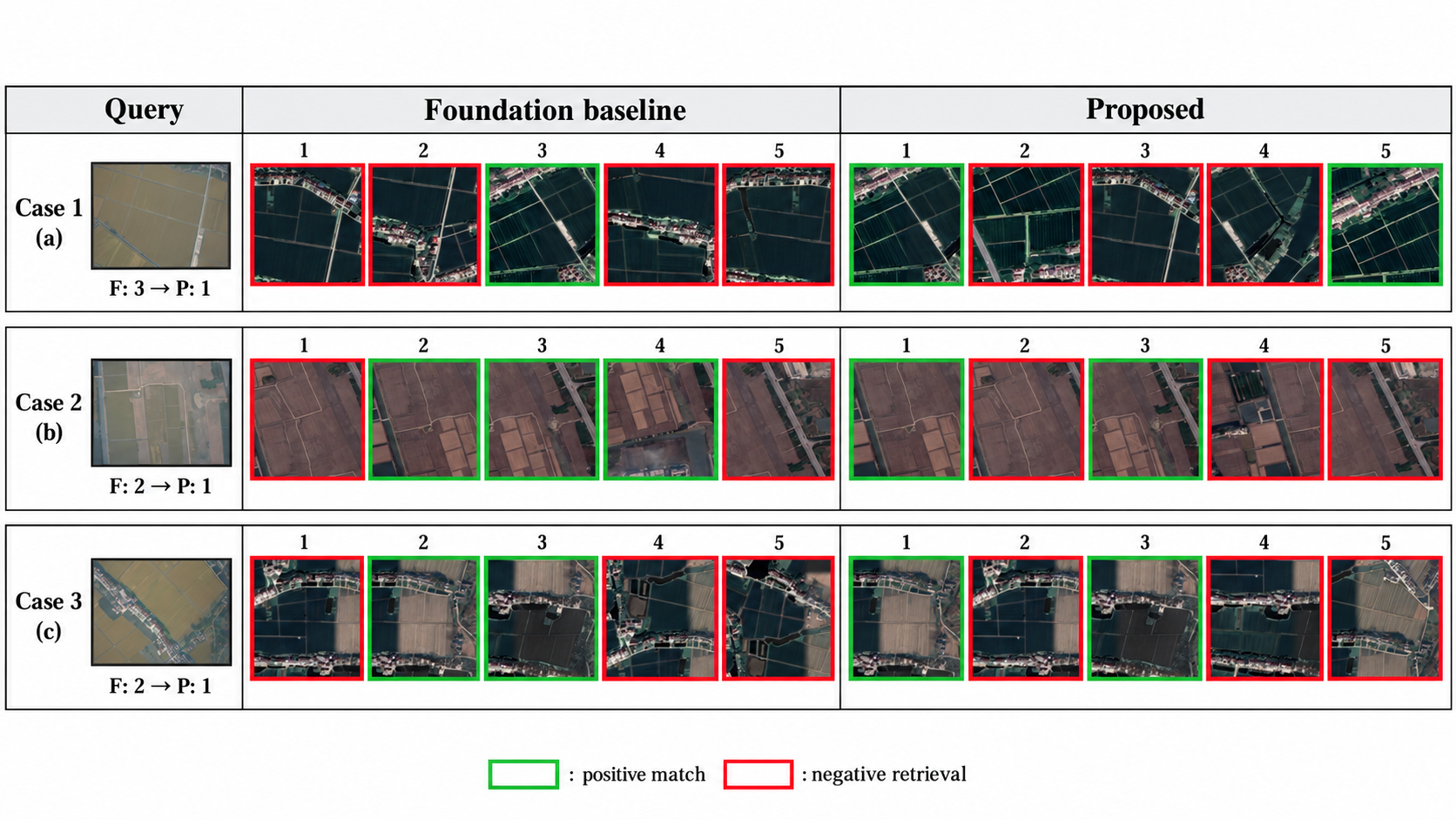}
\caption{Top-five UAV-VisLoc retrieval examples for the frozen DINOv3 baseline and SSP-DINO-Net. Green and red borders indicate positive and negative candidates, respectively.}
\label{fig:8}
\end{figure*}
\begin{figure*}[!t]
\centering
\includegraphics[width=0.82\textwidth]{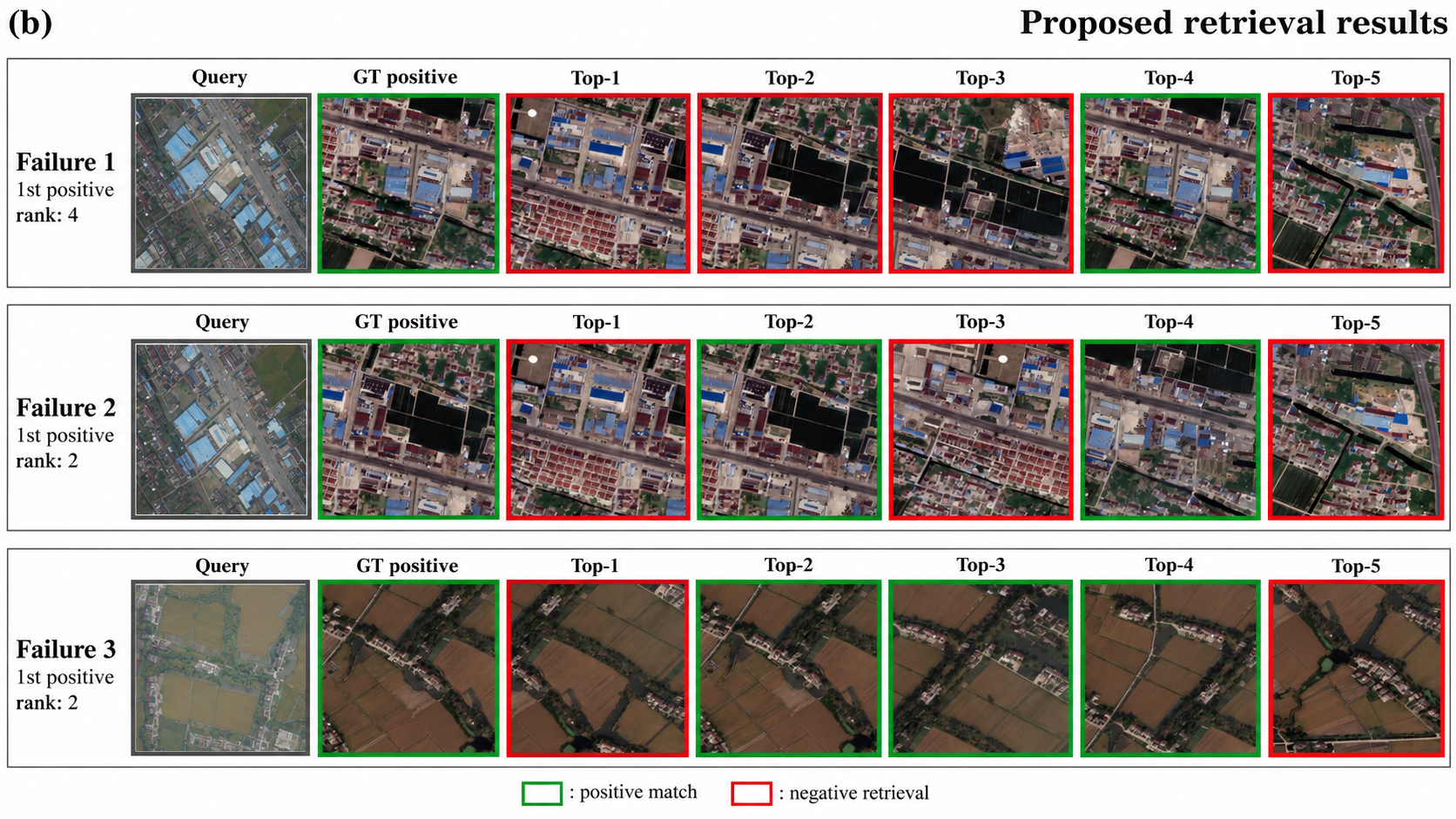}
\caption{Representative failure cases on UAV-VisLoc. Each row presents a UAV query, the ground-truth positive, and the top-five retrieved candidates; green and red borders denote positives and negatives.}
\label{fig:9}
\end{figure*}

\begin{table}[!t]\centering\caption{Training-data fraction analysis on UAV-VisLoc (\%).}\label{tab:6}

\scriptsize\setlength{\tabcolsep}{1.8pt}\renewcommand{\arraystretch}{1.13}

\begin{tabularx}{\columnwidth}{lYYYYYYY}\toprule

Training-data fraction & 1\% & 2\% & 5\% & 10\% & 25\% & 50\% & 100\% \\\midrule

R@1 & 3.97 & 8.28 & 13.91 & 32.45 & 65.56 & 92.38 & 98.68 \\

AP & 8.35 & 10.54 & 17.92 & 32.66 & 61.83 & 85.91 & 94.51 \\

\bottomrule\end{tabularx}\end{table}

\begin{table}[!t]\centering\caption{Training-epoch budget analysis on UAV-VisLoc (\%).}\label{tab:7}

\scriptsize\setlength{\tabcolsep}{1.8pt}\renewcommand{\arraystretch}{1.13}

\begin{tabularx}{\columnwidth}{lYYYYYY}\toprule

Epochs & 1 & 3 & 5 & 10 & 20 & 35 \\\midrule

R@1 & 69.21 & 90.73 & 91.72 & 96.69 & 98.68 & 98.68 \\

AP & 62.37 & 81.80 & 85.94 & 90.62 & 93.60 & 94.51 \\

\bottomrule\end{tabularx}\end{table}

Reducing the training fraction from 100\% to 50\% yielded R@1 of 92.38\%, a decrease of 6.30 percentage points relative to the full-data setting. At 25\% data, R@1 decreased to 65.56\%, with more substantial degradation at fractions below 10\%. These results suggest that pretrained representations can support high retrieval accuracy with half of the task-specific data, but severe data reduction still limits discriminative learning.

Convergence was rapid during the early epochs: R@1 reached 69.21\% after one epoch, 90.73\% after three epochs, 96.69\% after ten epochs, and 98.68\% after twenty epochs. R@1 remained 98.68\% at 35 epochs. The results indicate that strong top-ranked retrieval can be achieved before the full training schedule is completed; however, this observation concerns the tested data and optimization setting and does not establish universally faster convergence.

\subsection{Rotation Robustness and Qualitative Analysis}

\subsubsection{Heading Perturbation and Descriptor Consistency}

UAV queries were rotated from 0 to 330 degrees in 30-degree increments. The complete model was compared with a variant without angular FFT.

Across the 12 rotation angles, the complete model achieved mean R@1 of 95.34\%, compared with 78.01\% without angular FFT. Excluding the unrotated case, the corresponding means were 95.01\% and 77.07\%. Mean descriptor cosine similarity was 0.9367 for the complete model and 0.7878 for the ablation. Both retrieval and descriptor consistency therefore supported the role of angular Fourier magnitude modeling.

\subsubsection{Feature-Response Visualization}

Figure 6 compares feature responses for representative UAV queries and their positive satellite references under the full model, a frozen-backbone variant, and a variant without polar--frequency aggregation. The same feature layer, response computation, and normalization were used for all variants. The full model retained relatively continuous responses around road alignments, building outlines, and grouped geographic structures. The frozen backbone emphasized visually salient pretrained patterns, whereas removing polar--frequency aggregation yielded more diffuse and redistributed responses. These observations are consistent with the ablation results, although the visualizations alone do not establish causality.

\subsubsection{Spectral-Response Analysis}

Figure 7 presents spectral responses for actual UAV--satellite positive pairs. Most input spectral energy was concentrated at low and mid-low frequencies. The learned modulation weights produced relatively small residual corrections to the input spectrum. The trained spectral residual scale was $\alpha_f=0.0406$. The three low-, mid-, and high-frequency bands were analyzed separately to characterize their effective modulation. The learned response showed negative modulation across the three bands, with stronger attenuation at higher frequencies. Together with the 22.60-percentage-point R@1 decrease observed when the spectral branch was removed, this result supports the importance of spectral adaptation in the evaluated model.

\subsubsection{Retrieval Examples and Failure Cases}

Figure 8 shows top-five retrieval results for the frozen DINOv3 foundation baseline and the complete SSP-DINO-Net. In three representative cases, the first positive result for the foundation baseline appeared at ranks three, two, and lower positions, whereas the proposed model ranked the positive candidate higher. These examples illustrate improved candidate discrimination in the displayed scenes but should not be interpreted as a substitute for the aggregate evaluation.

Representative failure cases are shown in Fig. 9. Incorrect retrievals occurred primarily in regular industrial regions, farmland, and texture-poor areas, where different geographical locations may share similar road topology, building arrangements, or parcel geometry. In such scenes, global descriptors may remain ambiguous. Subsequent local geometric verification, candidate reranking, or geographically constrained reasoning could be explored to address these limitations.

\section{Conclusion}

An efficient adaptation framework based on remote-sensing-pretrained DINOv3 has been developed for UAV-to-satellite cross-view geo-localization under limited task-specific data and training budgets. Most pretrained backbone parameters were preserved, while the final two Transformer blocks were updated. ZSSA jointly modeled local spatial relationships and frequency statistics through zero-initialized residual branches, and PFA used radial--angular pooling and angular Fourier magnitudes to improve descriptor stability under heading changes.

On UAV-VisLoc, the proposed model achieved mean R@1 of 98.79\% and AP of 95.84\%. On SUES-200, R@1 reached 79.08\%, 88.90\%, 92.61\%, and 94.10\% at four flight altitudes. The controlled studies showed that R@1 reached 90.73\% after three epochs and 98.68\% after twenty epochs; with 50\% of the training data, R@1 remained 92.38\%. The component and rotation ablations supported the respective roles of spatial--spectral adaptation and angular-frequency aggregation. Remaining failures in repetitive and low-texture scenes motivate future work on local verification and geographically informed reranking.

\end{document}